\RequirePackage{iftex}
\RequireXeTeX
\documentclass[10pt,twocolumn,letterpaper]{article}
\usepackage[T1]{fontenc}
\usepackage{times,xcolor,graphicx,amsmath,amssymb,booktabs}
\usepackage[numbers,sort&compress]{natbib}
\usepackage[font=small,labelformat=simple,labelsep=period]{caption}
\usepackage{enumitem,placeins}
\definecolor{linkblue}{rgb}{0.21,0.49,0.74}
\usepackage[pagebackref,breaklinks,colorlinks,allcolors=linkblue]{hyperref}
\usepackage{needspace,stfloats,cuted,microtype}

\setlist[itemize]{noitemsep,leftmargin=*,topsep=0pt}

\makeatletter
\renewcommand{\@maketitle}{
  \newpage\null\vskip 0.375in
  \begin{center}
    {\Large\bfseries\@title\par}
    \vspace*{24pt}
    {\large\lineskip 0.5em
      \begin{tabular}[t]{c}\@author\space\end{tabular}\par}
    \vskip 0.5em
    \vspace*{12pt}
  \end{center}
}
\renewenvironment{abstract}{\centerline{\large\bfseries Abstract}\vspace*{12pt}\noindent\itshape\ignorespaces}{\vspace*{12pt}}
\renewcommand{\@seccntformat}[1]{\csname the#1\endcsname.~}
\renewcommand{\section}{\@startsection{section}{1}{0pt}{-10pt plus -2pt minus -2pt}{7pt}{\large\bfseries}}
\font\subsectionfont=ptmb scaled 1100
\renewcommand{\subsection}{\@startsection{subsection}{2}{0pt}{-8pt plus -2pt minus -2pt}{5pt}{\subsectionfont}}
\makeatother

\newcommand{\pihalf}{\pi_{0.5}}
\newcommand{\PipeKVTitle}{PipeKV: Low-Latency Inference for Flow-Matching Robot Policies via Progressive KV Refresh}
\hypersetup{pdftitle={\PipeKVTitle},pdfsubject={Robot policy inference with progressive KV refresh},pdfkeywords={robot learning, vision-language-action models, flow matching, inference acceleration}}

\author{
Di Wu\textsuperscript{1,*}\quad
Xiaohui Wang\textsuperscript{2,*}\quad
Rongtian Shen\textsuperscript{3}\quad
Lihao Shang\textsuperscript{1}\quad
Zhiwei Feng\textsuperscript{2,\textdagger}\\[4pt]
{\large\textsuperscript{1}Southeast University (seu.edu.cn), China}\\
{\large\textsuperscript{2}Northeastern University (neu.edu.cn), China}\\
{\large\textsuperscript{3}Harbin Institute of Technology (hit.edu.cn), China}\\[3pt]
{\small\textsuperscript{*}Equal contribution.\quad\textsuperscript{\textdagger}Corresponding author.}
}
\hypersetup{pdfauthor={Di Wu; Xiaohui Wang; Rongtian Shen; Lihao Shang; Zhiwei Feng}}
\title{\PipeKVTitle}
\date{}

\begin{document}
\maketitle

\begin{strip}
\centering
\includegraphics[width=0.88\textwidth]{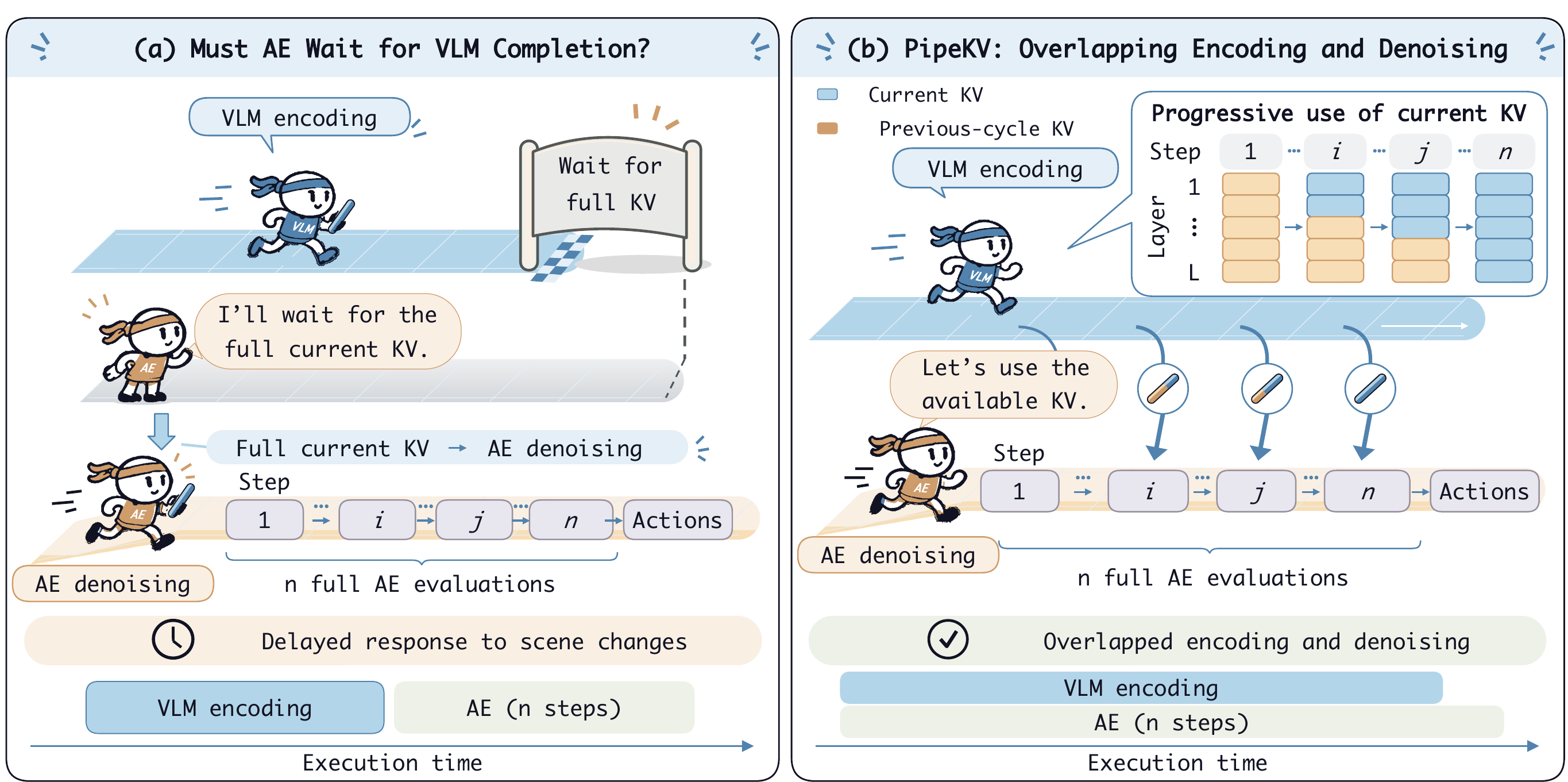}
\captionsetup{hypcap=false}
\captionof{figure}{
\textbf{PipeKV overlaps observation encoding and multi-step
denoising via layer-wise KV refresh.}
(a) Sequential inference: AE waits for the complete current KV
before denoising.
(b) PipeKV: AE starts with historical KV and progressively
incorporates current KV, enabling concurrent VLM encoding
and denoising.
}
\end{strip}
\begingroup
\setlength{\parskip}{0pt}

\begin{abstract}
Real-time robotic manipulation requires rapid action
updates, yet the inference latency of vision-language-action
(VLA) policies and world-action models (WAMs)
constrains closed-loop responsiveness.
To address this limitation, we propose PipeKV, a progressive KV refresh framework for robotic policies built on a decoupled architecture comprising a conditional backbone and an action expert, where conditioning information is conveyed through layer-wise key-value (KV) caches.
PipeKV leverages historical KV caches to initiate the action expert before the current observation has been fully encoded, while progressively incorporating KV caches from the current observation, thereby overlapping observation encoding with multi-step action generation.
To mitigate the conditional distribution shift between training with exclusively current-observation KV caches and inference with a mixture of historical and current-observation KV caches, we further construct temporally paired observations and generate stage-dependent mixed-KV conditioning.
PipeKV achieves task success rates of 96.45\% on LIBERO with $\pihalf$ and 91.06\% on RoboTwin 2.0 with Fast-WAM, while maintaining performance comparable to the corresponding baselines.
Notably, it also reduces inference time by 27.9\% and 26.6\%, respectively.
Real-robot experiments further demonstrate the feasibility of deploying PipeKV on physical robots, its ability to adapt in closed loop to target-location changes, and its improved task success rates over the corresponding baselines in highly dynamic environments.\enspace\mbox{Project Page: \href{https://wu-didi.github.io/PipeKV/}{PipeKV}}
\par
\end{abstract}
\endgroup

\section{Introduction}
Vision-language-action (VLA) models and world action models (WAMs) have recently emerged as important approaches to robotic manipulation. VLA models combine vision-language understanding with robot action learning~\cite{pi0,pi05}. WAMs incorporate world dynamics modeling into action learning, providing robots with richer environment representations and action generation capabilities~\cite{motus,lingbotva,fastwam}. In real-world manipulation, however, robots must promptly adjust their actions to changing observations in response to target motion, object state changes, and other dynamic disturbances. This places stringent demands on policy inference latency: models must generate accurate actions and respond promptly using the latest observations. Yet, the inference latency of current VLA models and WAMs still limits their capacity for real-time closed-loop control in dynamic environments~\cite{rtc,fastwam}.

Decoupled policies such as $\pihalf$ and Fast-WAM supply an iterative action expert (AE) with layer-wise KV caches from a conditioning backbone~\cite{pi05,fastwam}. Conventionally, encoding and denoising run sequentially because the AE waits for complete current-observation KV. V-AEFusion starts denoising with historical KV, switching conditioning only when the full current prefix is ready~\cite{vaefusion}. Reflex reduces response latency through streaming asynchronous execution~\cite{reflex}. These approaches motivate finer-grained coordination between layer-wise KV availability and iterative action generation.

Prior approaches that reduce per-pass computation or the number of denoising steps nevertheless have limitations. Model compression and lightweight designs typically reduce computation by modifying model size, network structure, or internal computational paths~\cite{efficientvla}. Token selection and feature caching also depend on specific computational strategies~\cite{vlacache,efficientvla}. Few-step generation shortens inference by reducing network evaluations, but also provides fewer opportunities to progressively refine actions along the generation trajectory. Approximations with larger step sizes may affect action accuracy and final task success rates~\cite{adavla,stageaware2step}. Beyond reducing per-pass computation or the number of denoising steps, an alternative remains to be explored. Can changes to inference execution further reduce latency while preserving the original model architecture and the complete multi-step action generation process?

$\pi_0$ and $\pihalf$ encode current observations with vision-language model (VLM) backbones~\cite{pi0,pi05}. Fast-WAM's video diffusion backbone encodes them into world representations for the AE at inference~\cite{fastwam}. With layer-wise KV conditioning, standard inference waits for complete backbone encoding and current KV before multi-step AE denoising, making their latencies additive~\cite{pi0,vaefusion}. V-AEFusion starts denoising early with historical KV but switches only when the full current prefix is ready, leaving layer-wise readiness unexploited~\cite{vaefusion}. Reflex reduces response latency by decoupling visual encoding and action generation through structured caching and streaming asynchronous execution~\cite{reflex}. We target finer-grained coordination of layer-wise current-KV readiness with multi-step AE denoising so ready conditioning promptly informs actions. Mixing historical and current KV at inference also requires addressing a distribution shift, as the original AE is typically trained with all-current KV.

To this end, we propose \textbf{PipeKV}, a low-latency
inference framework that overlaps observation encoding
with multi-step action denoising through progressive KV refresh.
PipeKV initiates denoising using previous-cycle KV
and progressively incorporates current-observation KV
according to a predefined layer-wise refresh schedule,
while preserving all action expert evaluations.
A mixed-KV conditioning adaptation strategy further
mitigates the distribution shift arising from the
combined use of historical and current KV.

The main contributions are summarized as follows:
\begin{itemize}
    \item \textbf{Progressive KV refresh.}
    We introduce PipeKV, a progressive KV refresh framework
    that overlaps observation encoding with multi-step action
    denoising through historical KV reuse and layer-wise
    conditioning updates, while preserving all action
    expert evaluations.

    \item \textbf{Mixed-KV conditioning adaptation.}
    We develop a training strategy that constructs
    denoising-stage-aligned mixed-KV conditions from
    temporally paired observations, mitigating the
    conditioning distribution shift between training
    and inference.

    \item \textbf{Cross-architecture validation.}
    Experiments on $\pihalf$ and Fast-WAM demonstrate
    p95 inference latency reductions of 27.9\% and 26.6\%,
    respectively, with success rates of 96.45\% on LIBERO
    and 91.06\% on RoboTwin 2.0. Real-robot evaluations
    further demonstrate practical applicability.
\end{itemize}

\section{Related work}
\paragraph{VLA models and WAMs.}
RT-1 explored training generalist policies on large-scale robot data~\cite{rt1}. Octo provides an open-source generalist policy trained on Open X-Embodiment~\cite{openx} and adaptable across robot settings~\cite{octo}.
VLA models combine vision-language pretraining with robot action learning. RT-2 represents actions as text tokens for joint training with vision-language tasks~\cite{rt2}; OpenVLA offers an open generalist policy with efficient fine-tuning for new tasks~\cite{openvla}.
SmolVLA adopts a compact model architecture~\cite{smolvla}.
$\pi_0$ and $\pihalf$ combine vision-language backbones with flow-matching AEs to generate continuous action sequences through iterative denoising~\cite{pi0,pi05}.
WAMs incorporate world dynamics modeling into robot action learning. Motus integrates understanding, video generation, and action experts across multiple joint modeling modes~\cite{motus}. LingBot-VA jointly learns frame prediction and action generation through autoregressive diffusion~\cite{lingbotva}. Fast-WAM retains video modeling during training but omits future video generation at inference~\cite{fastwam}.
Using $\pihalf$ and Fast-WAM as examples, we focus on the layer-wise KV cache interface linking conditioning backbones to iterative AEs for conditioning refresh and computational overlap.

\paragraph{Few-step action generation.}
Action sequence generation is central to robot policies: ACT predicts chunks to shorten the effective decision horizon~\cite{act}, whereas Diffusion Policy uses conditional diffusion~\cite{diffusionpolicy}.
TinyVLA combines a compact multimodal backbone with a diffusion policy decoder~\cite{tinyvla}; OpenVLA-OFT improves action generation efficiency through parallel decoding and action chunking~\cite{openvlaoft}.
Distillation and sampling optimization reduce iterative costs in diffusion and flow-matching policies primarily by reducing model evaluations. Consistency models underpin single- or few-step generation~\cite{consistency}; Consistency Policy achieves such action generation through consistency trajectory distillation~\cite{consistencypolicy}.
OneDP learns a single-step action generator by matching its distribution to the teacher policy's across noise levels~\cite{onedp}.
For flow-matching VLAs, SnapFlow combines flow-matching supervision with self-distillation based on two-step Euler updates to generate actions with one AE evaluation~\cite{snapflow}.
Wu et al. combine a long-interval flow-matching update with short-interval SnapFlow terminal refinement for two-step action generation~\cite{stageaware2step}.
AdaVLA adapts integration step sizes to the curvature of the generation trajectory and extrapolates directly to the endpoint in low-curvature regions, reducing model evaluations~\cite{adavla}.
In contrast to methods targeting iterative generation costs, we retain the original multi-step process. Progressive KV refresh overlaps observation encoding and action denoising to reduce end-to-end inference latency.

\paragraph{Cache reuse and pipelined inference.}
Generative models reduce inference costs through cache reuse and computational overlap. DeepCache reuses high-level U-Net features based on similarity between adjacent denoising steps~\cite{deepcache}. TeaCache estimates output differences from changes in timestep-modulated inputs to decide whether to reuse cached model outputs~\cite{teacache}.
DistriFusion reuses image patch features from the previous denoising step to overlap asynchronous communication and computation~\cite{distrifusion}; PipeFusion uses historical features for patch-level pipelining~\cite{pipefusion}.
For robot policies, V-AEFusion starts the AE early with historical KV but switches conditioning in full only after the complete current KV prefix is ready~\cite{vaefusion}. Reflex combines structured caching and streaming asynchronous execution to decouple and coordinate visual encoding and action generation, reducing response latency~\cite{reflex}.
Feature reuse, parallel execution, and asynchronous scheduling thus improve inference efficiency. Instead of full-prefix switching, we coordinate layer-wise current-observation KV availability with multi-step AE denoising, progressively introducing ready current conditioning into action generation. Mixed-KV conditioning adaptation prepares the AE for inference conditioned jointly on historical and current observations.

\section{PipeKV}
\label{sec:method}

\begin{figure*}[t]
\centering\includegraphics[width=\textwidth]{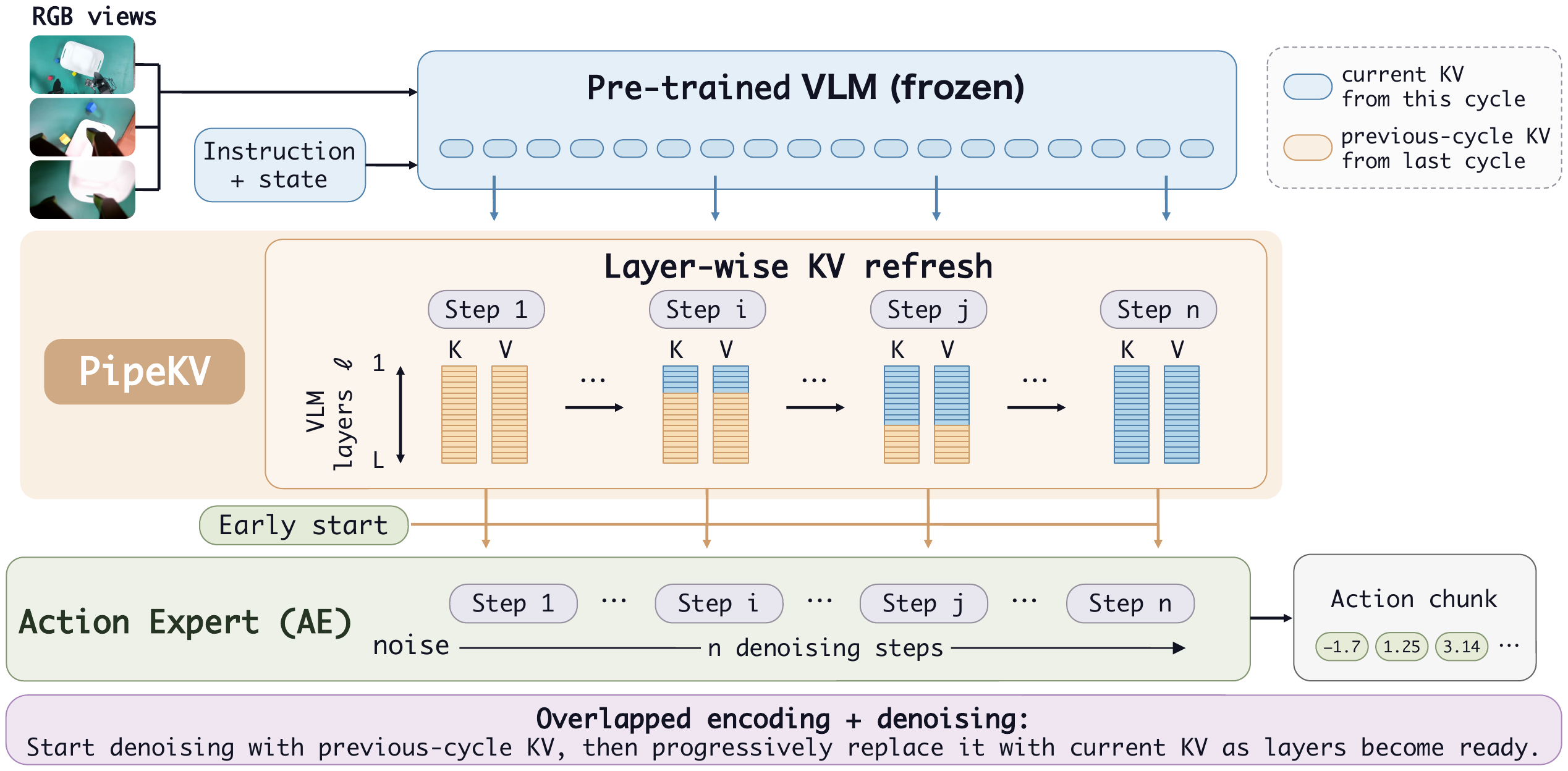}
\caption{\textbf{Overview of PipeKV.} VLM encoding overlaps with AE denoising. The predefined frontier $F_i$ selects current (blue) or historical (orange) KV with matching masks and positional information. Each step executes all $L$ AE layers and an Euler update. Here, $n=S$ is the configurable step count.}
\label{fig:method}
\end{figure*}

\subsection{Overview of PipeKV}
PipeKV targets policies with a layer-wise KV interface between a conditioning backbone and an AE, exemplified by $\pihalf$~\cite{pi05} in Figure~\ref{fig:method}. It overlaps current-observation encoding and multi-step denoising using previous-cycle KV, preserving complete backbone encoding and every AE evaluation. Each step waits for the current KV specified by its fixed refresh frontier before a full AE evaluation and Euler update. Layers beyond the frontier retain historical KV even when current KV is ready. Mixed-KV adaptation addresses the shift from all-current training to combined historical and current conditioning at inference.

\subsection{Problem setup}
At planning cycle $r$, the policy generates a length-$H$ action sequence from current observation $o^r$ and task instruction $q$. It replans after executing the first $R$ actions ($R\leq H$).
With $S$ denoising steps and $L$ backbone layers, the current-observation KV cache at layer $\ell$ is $C^r_\ell=(K^r_\ell,V^r_\ell)$.
Sequential inference computes all $\{C^r_\ell\}_{\ell=1}^L$ before denoising; PipeKV reuses the previous cycle's $\{C^{r-1}_\ell\}_{\ell=1}^L$ to start denoising during current-observation encoding.

In $\pihalf$, SigLIP and visual projection turn multi-view images into visual tokens; task instructions and preprocessed robot states are embedded into conditioning tokens.
An 18-layer Gemma backbone produces layer-wise prefix KV from these tokens.
The AE takes projected noisy actions and receives denoising time through time-conditioned AdaRMSNorm.
At each attention layer, action tokens query both prefix KV and their own KV.
Final normalization and output projection predict the flow field; multi-step Euler integration generates the action sequence.
PipeKV changes only the prefix KV source, preserving the AE architecture and denoising process.

\subsection{Layer-wise conditioning refresh}
The current prefix is generated layer by layer, allowing the action expert to start with historical KV and progressively incorporate current conditioning. At denoising step $i$, the refresh frontier $F_i$ denotes the number of layers using current KV. The first $F_i$ layers use current KV, while the remaining layers retain historical KV. The frontier is monotonically nondecreasing as denoising proceeds, satisfying $0\leq F_1\leq\cdots\leq F_S\leq L$. We set $F_1=0$ and $F_S=L$. Layer-wise conditioning is defined as
\begin{equation}
\widetilde C^{r,i}_\ell=
\begin{cases}
C^r_\ell,&\ell\leq F_i,\\
C^{r-1}_\ell,&\ell>F_i.
\end{cases}
\label{eq:conditioning}
\end{equation}
The main configuration uses $S=10$, $L=18$, and $F_i=2(i-1)$, giving $F=[0,2,4,6,8,10,12,14,16,18]$. This uniform frontier adds two layers of current conditioning between successive denoising steps. The first step uses only historical KV, and the final step uses complete current KV. The frontier is fixed in advance and does not depend on runtime completion speed. Figure~\ref{fig:method} illustrates the refresh process with generalized step indices; the main experiments use the ten-step configuration above.

To quantify current-KV use throughout denoising, we define the average current-KV usage ratio as
\begin{equation}
\rho=\frac{1}{SL}\sum_{i=1}^{S}F_i.
\end{equation}
The main frontier gives $\rho=90/180=0.5$. Full-cache switching, with all-historical KV for the first five steps and all-current KV for the last five, yields the same ratio. However, the two strategies distribute conditioning differently across network layers and denoising steps. Thus, $\rho$ describes only the aggregate use of current KV; the complete refresh frontier determines the source at each layer.

\subsection{Action expert adaptation to mixed KV}
The original action expert is trained with all-current KV, whereas layer-wise refresh introduces mixed conditioning from two time points. To adapt it to this distribution, we select current and historical observations from the same demonstration episode, clipping historical indices at episode boundaries. The two observations are encoded separately, and mixed KV is constructed according to Eq.~\eqref{eq:conditioning}. Given demonstration actions $x$ and Gaussian noise $\epsilon$, we sample $t$ from the base model's time distribution and retain the original interpolation and flow-matching objective~\cite{flowmatching,pi0}:
\begin{align}
x_t&=(1-t)x+t\epsilon,\\
\mathcal L&=\mathbb E\left[\left\|v_\theta(x_t,t;\widetilde C^{r,g(t)})-(\epsilon-x)\right\|_2^2\right].
\end{align}
In $\pihalf$, $g(t)=\operatorname{clip}(\operatorname{round}((1-t)S)+1,1,S)$ maps time $t$ to a denoising step index to select the corresponding frontier. Training and inference use the same layer-wise cache-source selection rule. Training constructs conditioning from the sampled $t$, while inference advances the frontier with each denoising step. Historical conditioning comes from observations within the same demonstration episode during training and from the previous planning cycle's caches during inference.

\subsection{Pipelined execution and synchronization}
Pipelined execution uses event synchronization to satisfy the cache dependencies specified by the refresh frontier. Current-observation encoding and the action expert run on separate CUDA streams, with the encoder recording a readiness event for each layer's KV. In cross-device execution, this event is recorded only after the corresponding KV transfer completes. Before each denoising step, the action expert waits for the deepest current layer specified by $F_i$ to become ready, then executes all action expert layers. Historical and current caches are retained until their reads in this inference call have completed. The policy inference call ends after all current layers and denoising steps are complete, and current caches are retained for reuse in the next planning cycle.

Taking the start of the inference call as time zero, let $a_\ell$ denote when the current KV at layer $\ell$ becomes ready.
Let $d_i$ denote the duration of denoising step $i$.
Ignoring resource contention and scheduling overhead, the completion time of that step satisfies
\begin{equation}
e_i=\max(e_{i-1},a_{F_i})+d_i,\qquad a_0=e_0=0,
\end{equation}
The completion time of a policy inference call is $\max(a_L,e_S)$, excluding the subsequent execution of $R$ actions. This recurrence describes the data dependencies introduced by the refresh frontier. Actual latency is additionally affected by resource contention, data movement, and host-side submission overhead.

At episode reset, historical caches and the action queue are cleared, and the first inference call uses all-current conditioning. The inference implementation used for evaluation also initializes the prefix cache, introducing additional cold-start overhead.

\section{Experiments}

\subsection{Experimental setup}

Experiments are conducted on LIBERO~\cite{libero}, LIBERO-Plus~\cite{liberoplus}, and RoboTwin 2.0~\cite{robotwin2}.
We report task success rate and model inference latency to measure task completion capability and inference time cost, respectively.

For LIBERO and LIBERO-Plus, we use $\pihalf$ as the base policy.
The visual encoder and VLM parameters are frozen, and only the action expert and the action and time projection layers undergo adaptation training.
Training consists of 10,000 parameter updates with an effective batch size of 32 and a peak learning rate of $10^{-4}$.
Inference retains the original 10-step denoising configuration, generates 50 actions per sequence, and replans after executing the first 10 actions.
We use the fixed KV refresh frontier defined in Section~\ref{sec:method}.
Each LIBERO task is independently evaluated 50 times, yielding 2,000 test episodes in total.
For RoboTwin 2.0, we integrate PipeKV into Fast-WAM~\cite{fastwam} and follow its original training configuration and Clean/Random evaluation protocol.

\Needspace{14\baselineskip}

\subsection{Experimental results}
\paragraph{Task performance on LIBERO.}
Table~\ref{tab:libero_comparison} reports success rates for four LIBERO suites and overall. Retaining ten complete AE evaluations, PipeKV achieves 96.45\% overall success, 0.55 percentage points below the all-current KV baseline (97.00\%; Table~\ref{tab:ablation_success}). Acceleration comes from overlapping current-observation encoding with multi-step action denoising (Section~\ref{sec:runtime_analysis}).

\begin{table}[!htbp]
\centering
\caption{\textbf{Task success rates on LIBERO (\%).}}
\label{tab:libero_comparison}
\small\setlength{\tabcolsep}{2.6pt}
\begin{tabular*}{\columnwidth}{@{\extracolsep{\fill}}lrrrrr@{}}
\toprule
Method & Spatial & Object & Goal & Long & Overall$\uparrow$\\
\midrule
OpenVLA~\cite{openvla} & 84.7\phantom{0} & 88.4\phantom{0} & 79.2\phantom{0} & 53.7\phantom{0} & 76.5\phantom{0}\\
OpenVLA-OFT~\cite{openvlaoft} & 97.6\phantom{0} & 98.4\phantom{0} & 97.9\phantom{0} & 94.5\phantom{0} & 97.1\phantom{0}\\
$\pi_0$~\cite{pi0} & 96.8\phantom{0} & 98.8\phantom{0} & 95.8\phantom{0} & 85.2\phantom{0} & 94.1\phantom{0}\\
$\pihalf$~\cite{pi05} & 98.8\phantom{0} & 98.2\phantom{0} & 98.0\phantom{0} & 92.4\phantom{0} & 96.9\phantom{0}\\
X-VLA~\cite{xvla} & 98.2\phantom{0} & 98.6\phantom{0} & 97.8\phantom{0} & 97.6\phantom{0} & 98.1\phantom{0}\\
Motus~\cite{motus} & 96.8\phantom{0} & 99.8\phantom{0} & 96.6\phantom{0} & 97.6\phantom{0} & 97.7\phantom{0}\\
LingBot-VA~\cite{lingbotva} & 98.5\phantom{0} & 99.6\phantom{0} & 97.2\phantom{0} & 98.5\phantom{0} & 98.5\phantom{0}\\
Fast-WAM~\cite{fastwam} & 98.2\phantom{0} & 100.0\phantom{0} & 97.0\phantom{0} & 95.2\phantom{0} & 97.6\phantom{0}\\
Faster-WAM~\cite{fasterwam} & 99.6\phantom{0} & 99.8\phantom{0} & 98.2\phantom{0} & 98.2\phantom{0} & 99.0\phantom{0}\\
\midrule
\textbf{PipeKV} ($\pihalf$) & 95.6\phantom{0} & 97.4\phantom{0} & 97.2\phantom{0} & 95.6\phantom{0} & 96.45\\
\bottomrule
\end{tabular*}
\end{table}

\begin{figure}[tbp]
\centering
\includegraphics[width=\columnwidth]{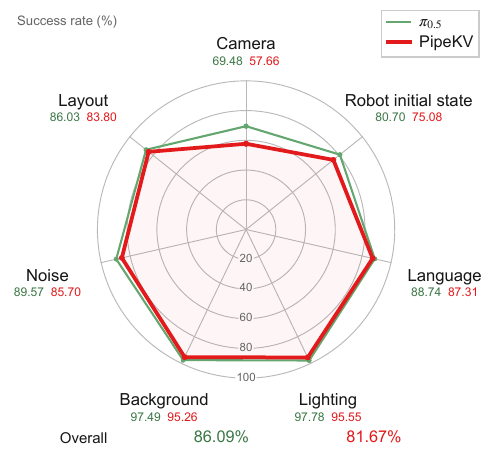}
\caption{\textbf{Paired success rates under LIBERO-Plus perturbations.} Both methods are based on the same publicly released LeRobot $\pihalf$ LIBERO weights and follow the official evaluation protocol.}
\label{fig:plus_comparison}
\end{figure}

\paragraph{Perturbation robustness on LIBERO-Plus.}
Figure~\ref{fig:plus_comparison} compares $\pihalf$ and PipeKV across seven perturbation types. Episode-weighted overall success is 81.67\% for PipeKV versus 86.09\% for the all-current KV baseline, a 4.42-percentage-point gap. Camera viewpoint perturbations yield the largest gap: 57.66\% for PipeKV versus 69.48\% for the baseline (11.82 percentage points).

Within each episode, historical and current KV derive from observations under the same perturbed external camera position or orientation~\cite{liberoplus}. Viewpoint-induced spatial localization uncertainty may interact with the temporal lag of historical observations. This may cause action deviations during early denoising with historical KV that later layer-wise current-KV updates may not fully correct.

\paragraph{Bimanual manipulation on RoboTwin.}
Table~\ref{tab:robotwin_comparison} compares bimanual manipulation performance on RoboTwin 2.0. Built on Fast-WAM, PipeKV follows its training procedure and Clean/Random evaluation protocol~\cite{fastwam}. It achieves success rates of 91.52\% (Clean), 90.60\% (Random), and 91.06\% overall, only 0.74 percentage points below Fast-WAM's 91.80\%. This near-baseline performance in both settings indicates that historical KV and layer-wise refresh do not appreciably impair bimanual action generation. With a 26.6\% reduction in model-call latency (Section~\ref{sec:runtime_analysis}), PipeKV coordinates observation encoding and multi-step action generation within a WAM architecture while preserving the original generation process and high success rates.

\begin{table}[!htbp]
\centering
\caption{\textbf{Success rates under the standard RoboTwin 2.0 evaluation (\%).} PipeKV builds on Fast-WAM and follows its training procedure and evaluation protocol.}
\label{tab:robotwin_comparison}
\small\setlength{\tabcolsep}{4pt}
\begin{tabular*}{\columnwidth}{@{\extracolsep{\fill}}lrrr@{}}
\toprule
Method & Clean & Random & Overall$\uparrow$\\
\midrule
$\pi_0$~\cite{pi0} & 65.92 & 58.40 & 62.2\\
$\pihalf$~\cite{pi05} & 82.74 & 76.76 & 79.8\\
Motus~\cite{motus} & 88.66 & 87.02 & 87.8\\
LingBot-VA~\cite{lingbotva} & 92.90 & 91.50 & 92.2\\
Fast-WAM~\cite{fastwam} & 91.88 & 91.78 & 91.8\\
Faster-WAM~\cite{fasterwam} & 92.8 & 92.3 & 92.6\\
\midrule
\textbf{PipeKV} (Fast-WAM) & 91.52 & 90.60 & 91.06\\
\bottomrule
\end{tabular*}
\end{table}

\subsection{Inference efficiency analysis}
\label{sec:runtime_analysis}

We compare sequential and pipelined inference for the VLA model $\pihalf$ and WAM model Fast-WAM.
All configurations use 10 denoising steps and generate 50 actions per call; we report the 95th percentile (p95) of model-call latency.
Fast-WAM's sequential baseline uses complete KV from the current observation.
For $\pihalf$, tests run on an NVIDIA RTX 3090 (BF16, batch size 1, CUDA Graphs), using 200 pairs of adjacent observations from 80 episodes.

\begin{figure}[tbp]
\centering\includegraphics[width=\columnwidth]{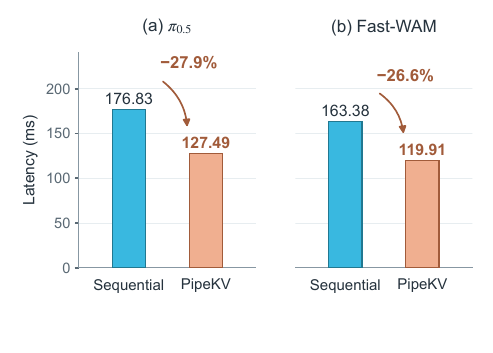}
\caption{\textbf{Latency measurements for sequential inference and PipeKV.} (a) $\pihalf$; (b) Fast-WAM. Both report p95 latency. Values above the bars are in milliseconds; arrows indicate PipeKV's latency reductions relative to sequential inference.}
\label{fig:runtime}
\end{figure}

\begin{table}[!htbp]
\centering
\caption{\textbf{Full-call and independently measured component latencies for $\pihalf$.}}
\label{tab:runtime_summary}
\small\setlength{\tabcolsep}{4pt}
\begin{tabular*}{\columnwidth}{@{\extracolsep{\fill}}lr@{}}
\toprule
Timed operation & Time (ms)\\
\midrule
Sequential inference (baseline) & 176.83\\
VLM encoding & 118.94\\
Single-step denoising & 5.77\\
VLM encoding + single-step denoising & 124.71\\
\midrule
\textbf{PipeKV} & 127.49\\
\bottomrule
\end{tabular*}
\end{table}

Figure~\ref{fig:runtime} and Table~\ref{tab:runtime_summary} show PipeKV's p95 latency reductions from 176.83 to 127.49\,ms (27.9\%) for $\pihalf$ and 163.38 to 119.91\,ms (26.6\%) for Fast-WAM.
The $\pihalf$ comparison holds model weights, KV conditioning schedules, and action expert evaluation counts fixed, validating the shorter inference critical path from pipelining.
These gains support PipeKV's applicability across VLA and WAM architectures.

Independently timed VLM encoding and single-step action denoising for $\pihalf$ take 118.94\,ms and 5.77\,ms, respectively.
Their sum (124.71\,ms) is a reference, not a measured latency of their combined execution.
PipeKV retains all 10 denoising steps, yet its measured p95 latency exceeds this reference by only 2.78\,ms (2.2\%).
This indicates substantial computational overlap between multi-step action denoising and observation encoding.
\FloatBarrier

\subsection{KV conditioning ablation}

\begin{figure}[tbp]
\centering
\includegraphics[width=\columnwidth]{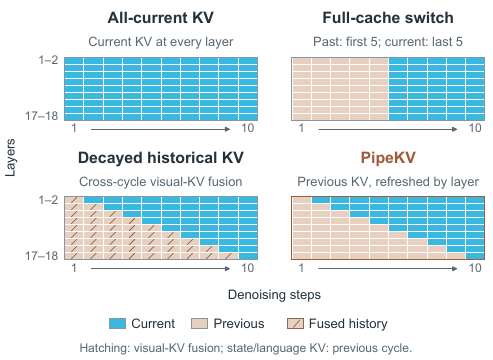}
\caption{\textbf{KV conditioning configurations.} Full-cache switching in the diagram corresponds to the conditioning rule of V-AEFusion~\cite{vaefusion}. Arrows indicate denoising steps from 1 to 10. Matrix rows span 18 layers from shallow to deep, with each cell representing two layers. Decayed historical KV and PipeKV share the same layer-wise allocation but differ in historical cache construction.}
\end{figure}

On LIBERO, we compare PipeKV and all-current KV with three alternatives.
V-AEFusion~\cite{vaefusion} switches the entire cache from historical to current KV after five of ten steps, matching PipeKV's average current-KV usage ratio ($\rho=0.5$).
Layer-wise without history uses PipeKV's frontier but retains only action-token self-attention in unrefreshed layers.
Decayed historical KV averages current and accumulated historical visual KV for the next cycle, retaining previous-cycle language and state KV.

Success rates use independently adapted models with equal training budgets, evaluated with ten denoising steps over 500 episodes in each of four LIBERO suites.
Latency follows the setup and timing boundaries in Section~\ref{sec:runtime_analysis}, using the same $\pihalf$ PipeKV 10k checkpoint across configurations to exclude parameter differences.
Tests use identical observation pairs and noise inputs, 20 warm-up iterations, and layer-wise, step-wise CUDA Graphs; reported p95 latency includes KV transfer and synchronization overhead.

\begin{table}[!htbp]
\centering
\caption{\textbf{Ablation of KV usage strategies.} Task success rates and inference latency are compared across configurations on LIBERO.}
\label{tab:ablation_success}
\small\setlength{\tabcolsep}{2pt}
\renewcommand{\arraystretch}{1.08}
\begin{tabular*}{\columnwidth}{@{\extracolsep{\fill}}lrr@{}}
\toprule
Configuration & Success (\%)$\uparrow$ & Latency (ms)$\downarrow$\\
\midrule
All-current KV (baseline) & \textbf{97.00} & 176.84\\
V-AEFusion~\cite{vaefusion} ($k=5$) & 93.75 & 149.79\\
Layer-wise without history & 91.30 & \textbf{127.41}\\
Decayed historical KV & 96.20 & 127.71\\
\midrule
\textbf{PipeKV} & 96.45 & 127.90\\
\bottomrule
\end{tabular*}
\end{table}

Table~\ref{tab:ablation_success} shows 96.45\% overall success for PipeKV, 0.55 percentage points below all-current KV and 2.70 points above V-AEFusion.
This favors layer-wise refresh over full-cache switching for retaining task performance.
Removing historical KV from unrefreshed layers lowers success to 91.30\%, confirming the importance of historical conditioning during progressive refresh.
Decayed historical KV achieves 96.20\%, with no appreciable benefit from accumulating visual history across cycles.
PipeKV's p95 latency is 127.90\,ms, versus 176.84\,ms for all-current KV and 149.79\,ms for V-AEFusion.
Progressive KV refresh thus reduces latency while preserving success rates close to all-current conditioning.
\FloatBarrier

\subsection{Temporal similarity of historical KV}

\begin{figure}[!t]
\centering
\includegraphics[width=\columnwidth]{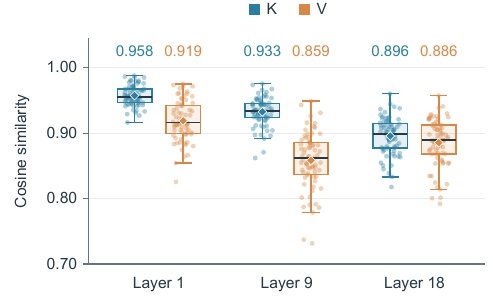}
\caption{\textbf{Temporal similarity of historical KV.} Distributions of K/V cosine similarity between camera observations 10 frames apart.}
\label{fig:temporal_kv_external}
\end{figure}

To examine temporal information retained in historical conditioning, we use a fixed set of 200 current observations from 80 archived LIBERO demonstration episodes, covering 35 task instructions.
Each is paired with an observation from 10 frames earlier in the same episode.
Using the same $\pihalf$ PipeKV checkpoint and the original preprocessing, we extract the visual KV actually supplied to the action expert.
Here, K denotes cached keys after rotary positional encoding.

Figure~\ref{fig:temporal_kv_external} compares the original-space similarity distributions of K and V at layers 1, 9, and 18.
Mean K similarities are 0.958, 0.933, and 0.896, respectively; the corresponding values for V are 0.919, 0.859, and 0.886.
These results indicate that KV from 10 frames earlier retains high temporal correlation at all three examined depths, although similarity varies across episodes.

\begin{figure*}[!t]
\centering
\includegraphics[width=\textwidth]{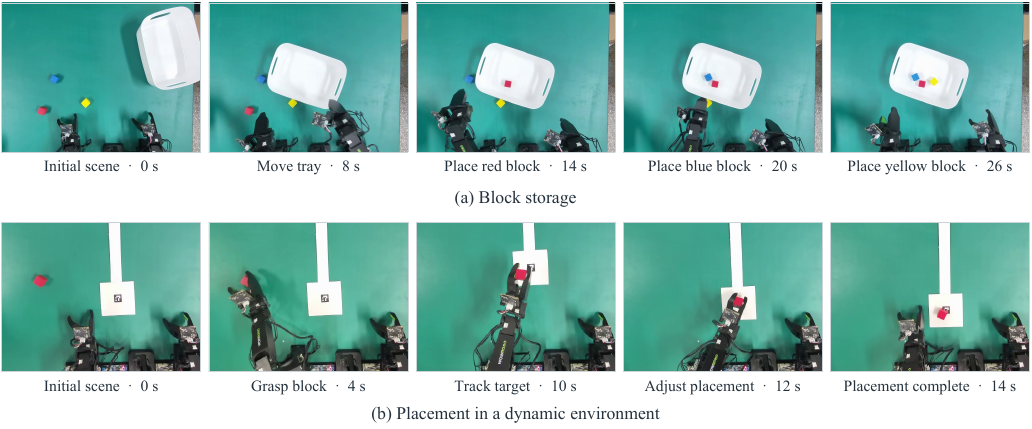}
\caption{\textbf{PipeKV execution sequences on two real-robot tasks.} (a) Block storage: the right arm moves the tray, and the left arm places three blocks into it sequentially. (b) The left arm holds a block, adjusts its position as the target board is moved externally, and completes placement.}
\label{fig:real_robot_demo}
\end{figure*}

\subsection{Real-robot experiments}

We further evaluate PipeKV's execution performance on two real-robot tasks: block storage and placement in a dynamic environment.
These tasks involve bimanual collaborative manipulation and dynamic target tracking, respectively.
We collect 200 and 300 training examples for the two tasks, respectively, and perform inference on an NVIDIA RTX 3090.
Using $\pihalf$ as the baseline, we conduct 30 independent trials per method on each task.

\begin{table}[!htbp]
\centering
\caption{\textbf{Success rates on two real-robot tasks.} Each method is evaluated in 30 trials per task. Success rates are percentages; bold indicates the higher success rate for each task.}
\label{tab:real_robot_results}
\small\setlength{\tabcolsep}{8pt}
\begin{tabular*}{\columnwidth}{@{\extracolsep{\fill}}lrr@{}}
\toprule
Task & $\pihalf$ & PipeKV \\
\midrule
Block storage & \textbf{93.33} & 90.00\\
\shortstack[l]{Placement in a\\dynamic environment} & 60.00 & \textbf{83.33}\\
\bottomrule
\end{tabular*}
\end{table}

Table~\ref{tab:real_robot_results} summarizes success rates for the two tasks.
Compared with $\pihalf$, PipeKV's success rate decreases by only 3.33 percentage points on block storage and increases by 23.33 percentage points on dynamic placement.
Figure~\ref{fig:real_robot_demo} shows representative execution sequences for both tasks.
In block storage, the robot coordinates both arms to move a tray and place blocks.
In dynamic placement, the robot adjusts its end effector to changes in the target board's position and completes the placement.

\Needspace{8\baselineskip}

\section{Conclusion}

To address the latency bottleneck in robot policy inference, we propose PipeKV, a low-latency inference framework based on progressive KV refresh.
PipeKV reuses historical KV to start action denoising early and progressively updates conditioning as current-observation KV becomes available layer by layer.
This overlaps conditioning backbone encoding with action generation.
Combined with mixed-KV conditioning adaptation, PipeKV mitigates the distribution shift caused by mixing historical and current observations, reducing latency while retaining the original denoising step count.
PipeKV reduces p95 inference latency by 27.9\% on $\pihalf$ and 26.6\% on Fast-WAM, while achieving overall success rates of 96.45\% on LIBERO and 91.06\% on RoboTwin 2.0.
Ablation studies validate the effectiveness of progressive refresh and historical KV reuse.
Real-robot experiments further demonstrate the method's practical performance in dynamic manipulation scenarios.
Future work will investigate adaptive KV reuse and
refresh scheduling to better balance inference latency
and task performance under dynamic observations.
\FloatBarrier

\section*{LLM Usage Statement}
The authors used OpenAI's ChatGPT solely to assist in editing and refining author-written code. No large language models or artificial intelligence tools were used for related work and citations, experimental design and execution, or analysis of results. Nor were they used for figures, tables, other visual materials, data preparation, or the formulation of research ideas, hypotheses, claims, and conclusions. The authors did not submit the full manuscript or substantial portions of it to large language model service providers to obtain review-style feedback. The authors take full responsibility for all submitted content.
\end{document}